\pdfoutput=1
\documentclass[11pt]{article}
\usepackage[margin=2.5cm]{geometry}
\usepackage[T1]{fontenc}
\usepackage{lmodern}
\usepackage{amsmath,amssymb}
\usepackage{graphicx}
\usepackage{booktabs}
\usepackage[numbers,sort&compress]{natbib}
\usepackage{xcolor}
\usepackage[colorlinks=true,linkcolor=blue!50!black,citecolor=blue!50!black,urlcolor=blue!50!black]{hyperref}
\usepackage{float}
\usepackage{placeins}

\newcommand{\Ls}{$L_s$}

\title{Mars-ENS: a lightweight ensemble model for probabilistic weather and dust forecasts on Mars}
\author{Minjong Cheon\\
\small Department of Computer Science, Korea National Open University, Seoul, South Korea\\
\small \texttt{jmj2316@mail.knou.ac.kr}}
\date{}

\begin{document}
\maketitle

\begin{abstract}
Weather forecasts are needed for the entry, descent, landing and surface operations of Mars missions, and airborne dust is the leading hazard. However, machine-learning emulators trained on Mars reanalyses have so far been deterministic, and their dust forecasts have not been shown to improve on persistence. Here we develop Mars-ENS, a lightweight ensemble model with 20 million parameters, which is trained on the OpenMARS reanalysis to predict winds and temperature on 35 levels, surface pressure, surface temperature, CO$_2$ ice and the column dust optical depth up to 10 sols ahead. In two Mars years that were not used during development (1,062 forecasts of 50 members), the ensemble mean of Mars-ENS has a lower root-mean-square error than persistence and climatology baselines in 95\% of all combinations of variable and lead time; the surface pressure error is 3.1 Pa at 1 sol and 8.5 Pa at 10 sols. Against a spherical Fourier neural operator and a U-Net trained on the same data, the error is lower in 96\% and 99.9\% of the combinations. Its probabilistic forecasts of dust growth reach areas under the ROC curve of 0.74--0.85. Prescribed-dust and leave-one-storm-out experiments on global dust storms show that Mars-ENS reproduces the atmospheric response to the 2018 storm once the dust is given, with errors 18--33\% lower in the free atmosphere, and that the growth of a global storm is forecast only for storms contained in the training years. A sparse autoencoder traces this forecast growth to ten of 2,048 internal features of the network, some of which are active only in the year of a training storm. Mars-ENS thus provides a probabilistic reference for weather prediction on Mars that can be trained in less than eight hours on one graphics processing unit (GPU).
\end{abstract}

\section{Introduction}
Weather is a direct operational constraint on Mars. Atmospheric density, winds and dust loading set the margins of entry, descent and landing \citep{vasavada2012}, and near-surface temperature, pressure and wind govern the thermal and power budgets of landed spacecraft \citep{martinez2017}. Dust is the leading hazard. Regional dust storms develop every Mars year, and in some years they merge into global events that raise the column dust optical depth over most of the planet for months \citep{zurek1993,kahre2017,montabone2015}. The global dust storm of 2018 (Mars year 34) raised the dust optical depth at the Curiosity rover above 8 and ended the Opportunity mission, while it warmed the middle atmosphere by tens of kelvin and changed the diurnal range of the surface temperature \citep{guzewich2019,kass2020,streeter2020}. A forecast of the Martian atmosphere several sols ahead, together with a measure of its uncertainty, is therefore of practical value for current robotic missions and for future human exploration.

Approaches to predicting the Martian atmosphere can be divided into three categories. The first is the general circulation model (GCM) and the reanalysis built on it. Mars GCMs resolve the thermal tides, baroclinic waves, the CO$_2$ cycle and radiatively active dust from the surface to above 80 km \citep{forget1999}, and the assimilation of orbital temperature and dust retrievals into such models \citep{lewis2007} has produced the MACDA \citep{montabone2014}, EMARS \citep{greybush2019} and OpenMARS \citep{holmes2020} reanalyses. These products are physically consistent and provide a multi-year record of Martian weather, but integrating a GCM is costly, and the lifting of dust is parameterized, so that the timing and size of large storms remain difficult to simulate \citep{newman2015,wang2015}. The second category is the machine-learning emulator trained on reanalysis or model output, following the models that now match operational forecasts on Earth \citep{bi2023,lam2023}. Roy et al. \citep{roy2026} laid out the design of a foundation model for the Martian atmosphere, from the available retrievals and reanalyses to its candidate applications, and Schmude et al. \citep{schmude2026} showed that a foundation model pretrained on partial differential equations can be fine-tuned into a skillful emulator with four Mars years of data, which improved the performance in a held-out year by 34.4\%. Aircast-Mars \citep{singh2026} introduced convolutions on the HEALPix grid and obtained stable hourly rollouts over one sol on the EMARS reanalysis; Mars 2.0 \citep{karpenko2026}, a surrogate of a planetary climate model, was fine-tuned on OpenMARS and remained stable over nearly six withheld Mars years; and MarsCast \citep{carroll2026} adapted the GraphCast network to the Mars Climate Database for forecasts of temperature and wind up to 10 days. A graph-based framework trained on OpenMARS forecast the dust column in five withheld Mars years, including a global dust storm year at its shorter horizons \citep{myler2026}, and temporal convolutional and dense encoder networks were applied to the time series at the InSight landing site \citep{uprety2025}. For dust itself, a convolutional recurrent network on daily dust maps improved on persistence by 18\% at a lead time of one sol \citep{montabone2026}. The third category learns from observations alone: MarsNet \citep{mengwall2026} alternates a learned forecast with a learned assimilation of orbital and lander observations and reports uncertainties that are close to calibrated.

Three gaps remain. The emulators trained on reanalysis are deterministic. On Earth, ensembles produced by generative models or by networks trained with the continuous ranked probability score (CRPS) have become the reference for medium-range forecasting \citep{price2025,lang2026}, because a single forecast carries no information on its own reliability; no such ensemble has been reported for the reanalysis-based forecasting of Mars. Dust, the variable of greatest operational interest, has also remained difficult for these emulators: global forecasts of the dust column have not been shown to improve on persistence beyond the first sol, and several models leave dust out of the predicted state. The evaluation of global dust storms, in turn, is constrained by their rarity: the reanalysis record contains three of them, and whether the growth of a storm over several sols is forecast when that storm is absent from the training years has not been tested in a controlled experiment.

\begin{figure}[!tbp]
\centering
\includegraphics[width=\textwidth]{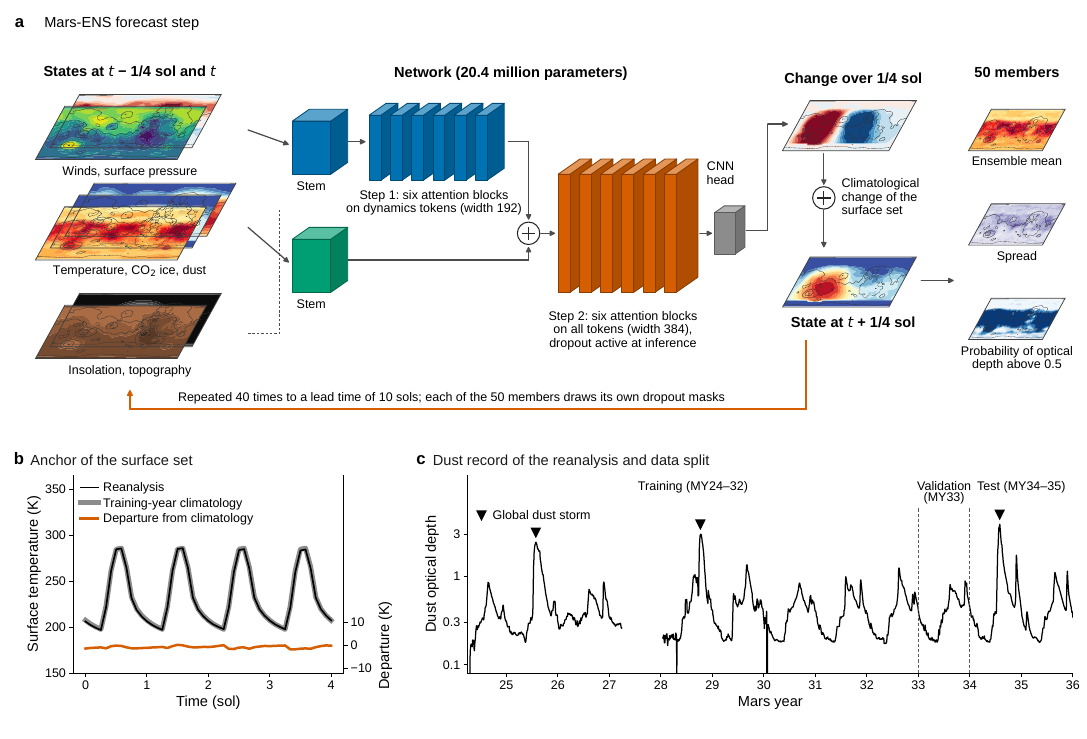}
\caption{\textbf{Overview of Mars-ENS.} \textbf{a}, One forecast step. The states at $t - 1/4$ sol and $t$ (109 channels each; the maps are reanalysis fields at \Ls\ = 225$^\circ$ of Mars year 35) enter two convolutional stems, one for the winds and surface pressure and one for temperature, surface temperature, CO$_2$ ice and dust; the insolation and the topography are added as forcing. Six attention blocks act on the dynamics tokens, six further blocks on all tokens, and a convolutional head returns the change over a quarter sol. For the surface set (surface temperature, air temperature on the 11 lowest levels and surface pressure) the network predicts the departure from the climatological change. The step is repeated 40 times to reach 10 sols, and 50 members with independent dropout masks give the ensemble mean, the spread and event probabilities (right: dust optical depth at a lead time of 5 sols). \textbf{b}, Surface temperature at one equatorial grid point over four sols (black), its training-year climatology (gray) and the departure that the network predicts (vermilion). \textbf{c}, Dust optical depth of the reanalysis averaged between 60$^\circ$S and 60$^\circ$N (six-sol running median) with the training, validation and test years; triangles mark the three global dust storms.}
\label{fig:concept}
\end{figure}

Here we develop Mars-ENS, a lightweight probabilistic model of the Martian atmosphere that addresses these gaps (Fig.~\ref{fig:concept}). Mars-ENS adapts the Sonny-ENS architecture and training sequence \citep{cheon2026sonny,cheon2026sonnyens} to Mars: a transformer with 20 million parameters advances the full atmospheric state, including the dust column, in steps of a quarter sol, and dropout kept active at inference generates the ensemble members. The model is evaluated in two Mars years withheld from development against persistence and climatology baselines, a spherical Fourier neural operator, a U-Net and point time-series models; an ablation study and event-based scores of dust growth show where its skill comes from. Global dust storms are then examined with three experiments: prescribed-dust forecasts, which isolate the response of the atmosphere to a storm; leave-one-storm-out training, which tests whether the growth of a storm is forecast when the storm has not been seen; and a sparse autoencoder, which identifies the internal features that carry the forecast of this growth.

\section{Results}
\subsection{Overview of Mars-ENS}
Mars-ENS is trained on the OpenMARS reanalysis \citep{holmes2020} on its 5$^\circ$ grid with 35 sigma levels. The state has 109 channels: the zonal wind, meridional wind and temperature on all levels, surface pressure, surface temperature, CO$_2$ ice and the column dust optical depth. From the states at $t - 1/4$ sol and $t$, the network predicts the change to $t + 1/4$ sol, and the forecast is rolled out for 40 steps to a lead time of 10 sols (Fig.~\ref{fig:concept}a). Three elements of the design are specific to Mars. The surface temperature swings by more than 80 K between day and night (Fig.~\ref{fig:concept}b), so that a network trained on the raw change spends its capacity on the diurnal cycle. For the surface set (surface pressure, surface temperature and the air temperature on the 11 lowest levels), Mars-ENS therefore predicts the departure from the climatological change of the training years, which is an order of magnitude smaller. The ensemble, in turn, is produced by a single network: after one-step training with a mean-square error, the network is trained with the fair CRPS of two members that differ only in their dropout masks, and is then fine-tuned on rollouts of up to 10 sols. The years, finally, are divided by Mars year (Fig.~\ref{fig:concept}c): Mars years (MY) 24--32 are used for training, MY33 for every design decision, and MY34--35 are scored once with the final model. The test years contain the global dust storm of 2018, whereas the training years contain those of MY25 and MY28. The complete training takes 7.7 hours on one NVIDIA A40 graphics processing unit (GPU), and a 50-member forecast to 10 sols takes about three seconds (Methods).

\subsection{Performance evaluation of Mars-ENS}
\begin{figure}[!tbp]
\centering
\includegraphics[width=\textwidth]{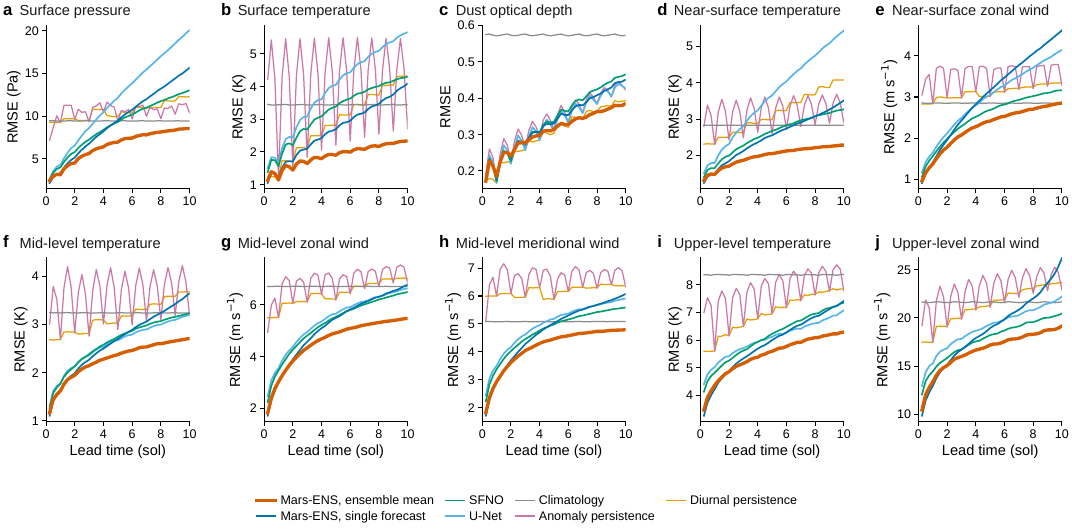}
\caption{\textbf{Forecast error of Mars-ENS in the test years.} Latitude-weighted RMSE against lead time for 1,062 forecasts started every 1.25 sols in MY34--35. \textbf{a}, Surface pressure. \textbf{b}, Surface temperature. \textbf{c}, Dust optical depth. \textbf{d},\textbf{e}, Temperature and zonal wind on the lowest level. \textbf{f}--\textbf{h}, Temperature, zonal wind and meridional wind at $\sigma = 0.56$. \textbf{i},\textbf{j}, Temperature and zonal wind at $\sigma = 0.009$. The Mars-ENS ensemble mean uses 50 members; the single forecast is the same architecture after one-step training.}
\label{fig:rmse}
\end{figure}

Because the Martian climate repeats closely from year to year, simple references are hard to beat, and we begin with four of them in the test years: persistence, diurnal persistence, anomaly persistence and the training-year climatology (Methods). Figure~\ref{fig:rmse} shows the latitude-weighted root-mean-square error (RMSE) of ten headline variables against the lead time, and Table~\ref{tab:rmse} lists the values at 1, 5 and 10 sols. For surface pressure, the RMSE of Mars-ENS is 3.11 Pa at 1 sol, 6.95 Pa at 5 sols and 8.54 Pa at 10 sols, whereas the best baseline stays between 9.2 and 9.4 Pa. For the temperature and winds at the middle and upper levels and near the surface, Mars-ENS is below the best baseline at every lead time from 0.25 to 10 sols; the mid-level zonal wind error is 3.03 m s$^{-1}$ at 1 sol against 5.51 m s$^{-1}$ and 5.47 m s$^{-1}$ at 10 sols against 6.71 m s$^{-1}$. For surface temperature, Mars-ENS is below the best baseline at 38 of the 40 lead times, with 1.14 K at 1 sol and 2.34 K at 10 sols against 1.18 K and 2.71 K. Over all 109 channels and 40 lead times, the ensemble mean has the lower RMSE in 95.1\% of the combinations, and the mean reduction against the best baseline is 23.8\%, 17.5\%, 13.3\% and 8.0\% at 1, 3, 5 and 10 sols.

\begin{table}[!tbp]
\centering
\caption{RMSE in the test years (MY34--35) at lead times of 1 / 5 / 10 sols. The best baseline is the lowest of persistence, diurnal persistence, anomaly persistence and climatology at each lead time. Dust is scored on the 910 forecasts outside the global dust storm season of MY34 (\Ls\ = 180--300$^\circ$), which is examined separately.}
\label{tab:rmse}
\resizebox{\textwidth}{!}{%
\begin{tabular}{lcccc}
\toprule
Variable & Mars-ENS & SFNO & U-Net & Best baseline\\
\midrule
Surface pressure (Pa) & 3.11 / 6.95 / 8.54 & 3.99 / 9.31 / 13.0 & 4.28 / 12.1 / 20.1 & 9.23 / 9.42 / 9.41\\
Surface temperature (K) & 1.14 / 1.90 / 2.34 & 1.57 / 3.39 / 4.30 & 1.64 / 4.05 / 5.66 & 1.18 / 2.21 / 2.71\\
Dust optical depth & 0.076 / 0.130 / 0.165 & 0.079 / 0.158 / 0.209 & 0.083 / 0.167 / 0.227 & 0.083 / 0.163 / 0.212\\
Temperature, lowest level (K) & 1.48 / 2.05 / 2.28 & 1.65 / 2.68 / 3.27 & 1.79 / 3.65 / 5.43 & 2.29 / 2.60 / 2.83\\
Zonal wind, lowest level (m s$^{-1}$) & 1.37 / 2.41 / 2.85 & 1.56 / 2.69 / 3.16 & 1.65 / 3.05 / 4.15 & 2.83 / 2.86 / 2.86\\
Temperature, $\sigma = 0.56$ (K) & 1.62 / 2.37 / 2.70 & 1.77 / 2.74 / 3.23 & 1.77 / 2.67 / 3.19 & 2.68 / 2.89 / 3.19\\
Zonal wind, $\sigma = 0.56$ (m s$^{-1}$) & 3.03 / 4.92 / 5.47 & 3.47 / 5.54 / 6.50 & 3.55 / 5.66 / 6.64 & 5.51 / 6.18 / 6.71\\
Meridional wind, $\sigma = 0.56$ (m s$^{-1}$) & 2.93 / 4.46 / 4.79 & 3.37 / 4.98 / 5.59 & 3.49 / 5.18 / 5.91 & 5.08 / 5.08 / 5.08\\
Temperature, $\sigma = 0.009$ (K) & 4.36 / 5.59 / 6.29 & 4.82 / 6.22 / 7.35 & 5.02 / 6.12 / 7.08 & 5.60 / 6.94 / 7.79\\
Zonal wind, $\sigma = 0.009$ (m s$^{-1}$) & 13.4 / 17.2 / 19.2 & 14.4 / 18.2 / 20.4 & 15.3 / 19.3 / 22.2 & 17.4 / 21.1 / 21.7\\
\bottomrule
\end{tabular}}
\end{table}

Beyond these statistical baselines, Mars-ENS also outperforms two deterministic networks trained on the same data, inputs and schedule: a spherical Fourier neural operator (SFNO) \citep{bonev2023} with 21.1 million parameters and a convolutional U-Net \citep{ronneberger2015}. Both networks are below the baselines at short lead times, and their errors grow faster with lead time than that of the ensemble mean (Fig.~\ref{fig:rmse}). At 10 sols the surface pressure error is 13.0 Pa for the SFNO and 20.1 Pa for the U-Net against 8.54 Pa for Mars-ENS, and the surface temperature error is 4.30 K and 5.66 K against 2.34 K. The ensemble mean has the lower RMSE in 96.1\% of all channel and lead-time combinations against the SFNO, with a mean reduction of 9.4\% at 1 sol and 12.6\% at 10 sols, and in 99.9\% against the U-Net. A single Mars-ENS forecast after one-step training is close to the ensemble mean during the first sol and departs from it afterwards (3.33 Pa against 3.11 Pa at 1 sol and 15.7 Pa against 8.54 Pa at 10 sols for surface pressure), which indicates that the gain at long lead times comes from the probabilistic training and the ensemble rather than from the architecture alone.

For dust, the comparison depends on the season. In the 910 forecasts outside the global dust storm season of MY34, the RMSE of the dust optical depth is 0.076, 0.130 and 0.165 at 1, 5 and 10 sols against 0.083, 0.163 and 0.212 for persistence, the best baseline, and Mars-ENS is below persistence at every lead time (Table~\ref{tab:rmse}). In the 152 forecasts started within the storm season, where the optical depth changes by more than its seasonal mean within days, the RMSE at 1 sol is 0.45 for Mars-ENS and 0.39 for persistence, while the CRPS of the ensemble is lower than that of every reference (0.148 against 0.177 at 1 sol). The storm is examined in the last three subsections.

\begin{figure}[!tbp]
\centering
\includegraphics[width=\textwidth]{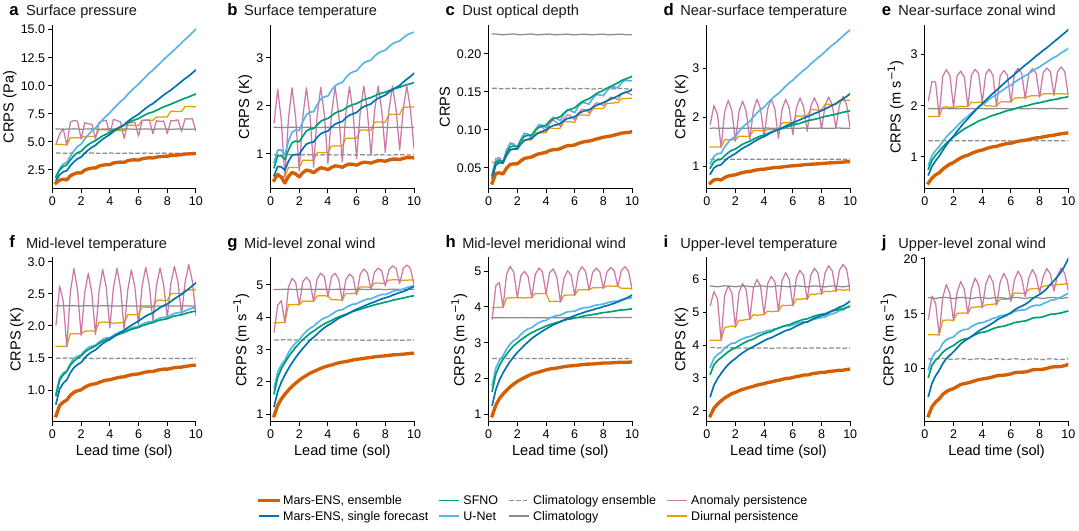}
\caption{\textbf{Probabilistic skill of Mars-ENS in the test years.} As Fig.~\ref{fig:rmse}, for the fair CRPS. For the deterministic forecasts the CRPS is the mean absolute error. The dashed gray line is the climatological ensemble, whose members are the analyses of the nine training years at the same season and time of day.}
\label{fig:crps}
\end{figure}

The ensemble is also a probabilistic forecast in its own right. Figure~\ref{fig:crps} shows the CRPS against that of the references, to which a climatological ensemble built from the nine training years is added. The CRPS of Mars-ENS is below the best reference at every lead time for surface pressure, dust, and the temperature and winds at the middle and upper levels, and in 91.1\% of all channel and lead-time combinations. Expressed as a skill score against the best reference, the gain at 1, 3 and 5 sols is 60\%, 33\% and 20\% for surface pressure, 51\%, 30\% and 21\% for the mid-level zonal wind, 44\%, 26\% and 19\% for the mid-level temperature and 25\%, 26\% and 26\% for dust. The ratio of the ensemble spread to the error of the ensemble mean is between 0.69 and 0.91 for surface pressure, temperature and winds at lead times from 1 to 10 sols. A single network with dropout thus provides a usable ensemble for Mars at a small fraction of the cost of a perturbed GCM ensemble.

\begin{figure}[!tbp]
\centering
\includegraphics[width=0.8\textwidth]{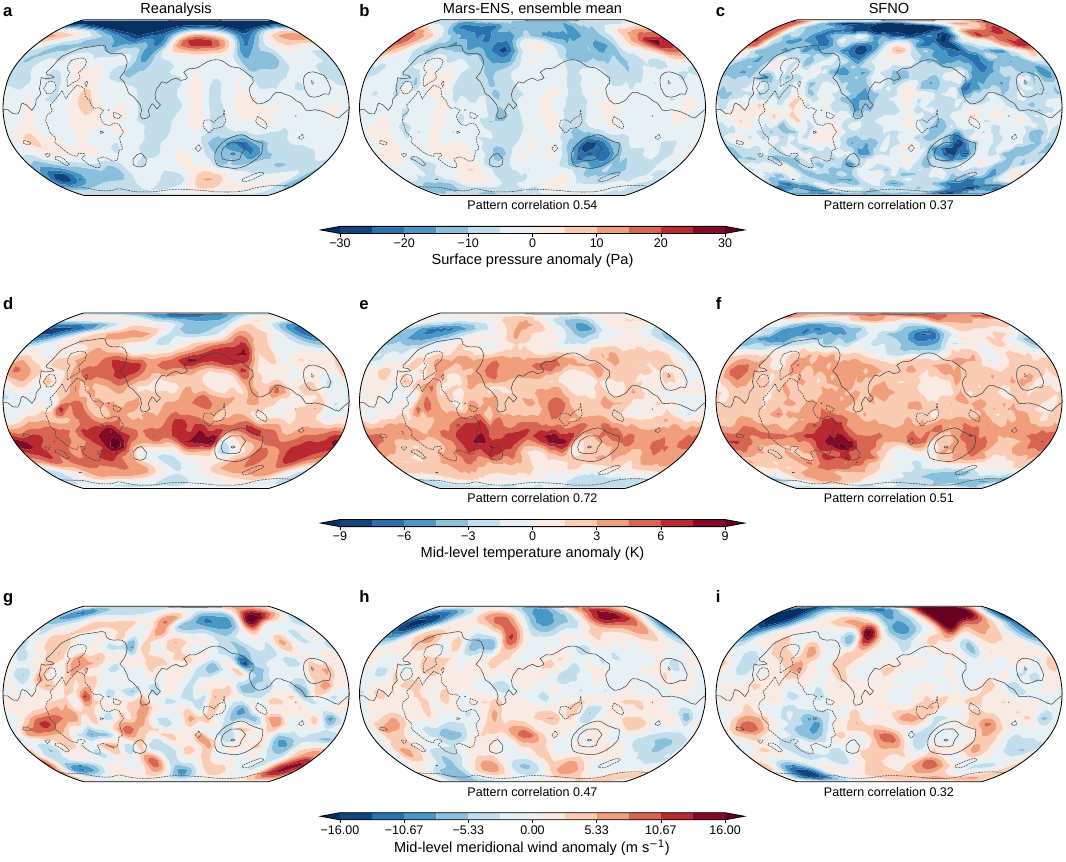}
\caption{\textbf{Example forecast at a lead time of five sols.} Departures from the training-year climatology for a forecast started at \Ls\ = 18.8$^\circ$ of MY34. \textbf{a}--\textbf{c}, Surface pressure in the reanalysis, the Mars-ENS ensemble mean and the SFNO. \textbf{d}--\textbf{f}, Temperature at $\sigma = 0.56$. \textbf{g}--\textbf{i}, Meridional wind at $\sigma = 0.56$. Thin contours show the topography. The pattern correlation with the reanalysis is given below each forecast.}
\label{fig:case}
\end{figure}

Figure~\ref{fig:case} shows a forecast started at \Ls\ = 18.8$^\circ$ of MY34 as an example. Five sols later, the ensemble mean places the low-pressure anomaly over the Hellas basin and the high-latitude wave pattern of the northern hemisphere, and it reproduces the band of warm mid-level temperature anomalies in the tropics and southern mid-latitudes. The pattern correlations with the reanalysis are 0.54 for surface pressure, 0.72 for mid-level temperature and 0.47 for the mid-level meridional wind, against 0.37, 0.51 and 0.32 for the SFNO.

\begin{figure}[!tbp]
\centering
\includegraphics[width=\textwidth]{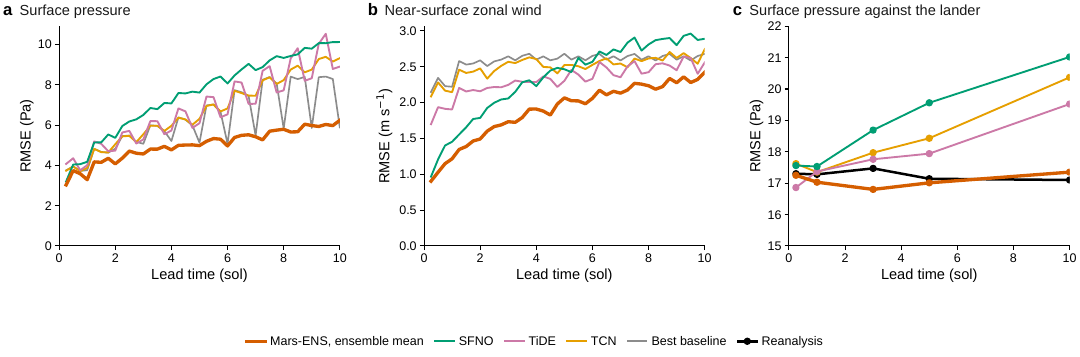}
\caption{\textbf{Forecasts at the InSight landing site.} \textbf{a},\textbf{b}, RMSE of surface pressure and of the zonal wind on the lowest level against the reanalysis at the grid box of the lander, for the 1,062 test forecasts. TCN and TiDE are point time-series models retrained on the same training years. \textbf{c}, RMSE of surface pressure against the pressure measured by the lander; the black line is the reanalysis itself at the valid times of the forecasts.}
\label{fig:insight}
\end{figure}

A global model can also be judged at a single site. At the grid box of the InSight lander (2.5$^\circ$N, 135$^\circ$E), we compare the forecasts with the temporal convolutional network (TCN) and the time-series dense encoder (TiDE) of Uprety et al. \citep{uprety2025}, retrained on our training years (Fig.~\ref{fig:insight}). Against the reanalysis at this grid box, the surface pressure error of Mars-ENS is 3.29 Pa at 1 sol and 6.23 Pa at 10 sols, compared with 3.87 Pa and 9.32 Pa for the TCN and 4.01 Pa and 8.90 Pa for TiDE; for the near-surface zonal wind the errors are 1.21 and 2.42 m s$^{-1}$ against 2.14 and 2.74 m s$^{-1}$ (TCN) and 1.90 and 2.56 m s$^{-1}$ (TiDE). Mars-ENS is below both point models at every lead time for both variables. Against the pressure measured by the lander \citep{banfield2020} in 610 of the test forecasts, the reanalysis itself has an RMSE of 17.1--17.5 Pa. The Mars-ENS forecast stays at this level through 10 sols (16.8--17.4 Pa), whereas the error grows to 21.0 Pa for the SFNO, 20.4 Pa for the TCN and 19.5 Pa for TiDE. The global ensemble keeps its advantage at a single location, and against the lander it adds no error beyond that of the reanalysis on which it was trained. Which elements of the design produce this skill is examined next.

\subsection{Contribution of the design choices: ablation study}
\begin{figure}[!tbp]
\centering
\includegraphics[width=\textwidth]{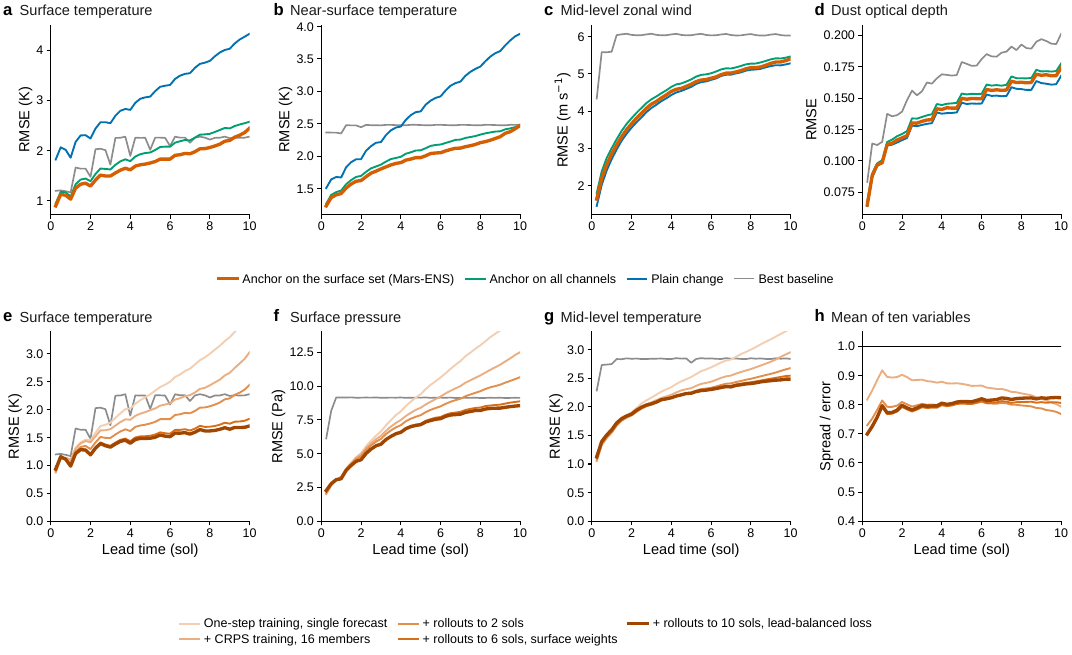}
\caption{\textbf{Contribution of the design choices in the validation year.} RMSE against lead time for 527 forecasts of 16 members in MY33. \textbf{a}--\textbf{d}, Definition of the training target at the stage of rollouts to 2 sols: the plain change over a quarter sol, the departure from the climatological change for all channels, and the departure for the surface set only (Mars-ENS). \textbf{e}--\textbf{g}, Training stages of Mars-ENS added one at a time, from light to dark. \textbf{h}, Ratio of ensemble spread to the error of the ensemble mean, averaged over the ten headline variables.}
\label{fig:ablation}
\end{figure}

We repeat the evaluation on the validation year (MY33, 527 forecasts) for variants of the model. The first set of variants differs in the definition of the training target at the same training stage (Fig.~\ref{fig:ablation}a--d). With the plain change over a quarter sol as the target for all channels, the surface temperature error is 1.86 K at 1 sol and 4.33 K at 10 sols, above the best baseline at every lead time. Predicting the departure from the climatological change reduces these values to 1.03 K and 2.45 K, and the near-surface air temperature error at 10 sols from 3.89 K to 2.48 K. Applying the anchor to all channels, however, raises the error of the free-atmosphere winds (3.00 m s$^{-1}$ against 2.71 m s$^{-1}$ for the mid-level zonal wind at 1 sol). Restricting the anchor to the surface set, as in Mars-ENS, keeps the gain at the surface and recovers about half of this difference (2.85 m s$^{-1}$).

The second set adds the training stages one at a time (Fig.~\ref{fig:ablation}e--h). After one-step training, the single forecast has a surface pressure error of 15.4 Pa at 10 sols. Training with the CRPS and averaging 16 members reduces it to 12.5 Pa, rollouts to 2 sols to 10.7 Pa, rollouts to 6 sols with larger weights on the surface variables to 8.87 Pa, and rollouts to 10 sols with a lead-balanced loss to 8.55 Pa. The surface temperature error at 10 sols falls in the same sequence from 3.68 K to 3.03, 2.45, 1.84 and 1.71 K, and the mid-level temperature error from 3.37 K to 2.49 K. The error at the first step changes little (0.88 to 0.94 K for surface temperature), and the ratio of spread to error stays near 0.8 from the first rollout stage on. Increasing the ensemble from 16 to 50 members lowers the RMSE at 10 sols by a further 1.5--2\%. In short, the anchor sets the skill at the surface, and the rollout stages set it beyond a few sols.

\subsection{Probabilistic forecasts of dust growth}
\begin{figure}[!tbp]
\centering
\includegraphics[width=\textwidth]{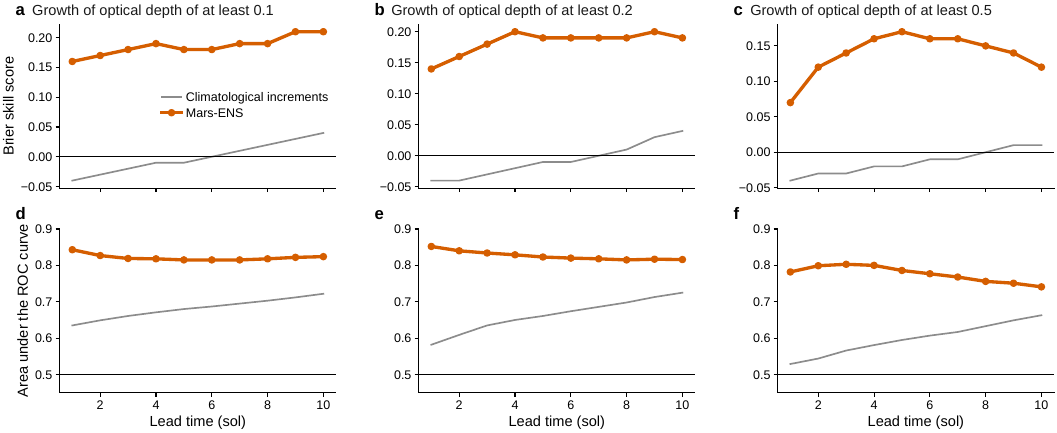}
\caption{\textbf{Probabilistic forecasts of dust growth in the test years.} \textbf{a}--\textbf{c}, Brier skill score against the event frequency for an increase of the dust optical depth of at least 0.1, 0.2 and 0.5 between the start and the lead time. \textbf{d}--\textbf{f}, Area under the ROC curve for the same events. The gray line is an ensemble of the increments observed in the nine training years over the same interval of the season.}
\label{fig:events}
\end{figure}

A forecast of the dust column is of most use when it warns of an increase. We therefore define an event at each grid point as an increase of the dust optical depth by at least 0.1, 0.2 or 0.5 between the start of the forecast and a lead time of 1 to 10 sols, and take the fraction of members with the event as the forecast probability. The events are rare: in the test years they occur at 5--12\%, 2--6\% and 1--3\% of the grid points for the three thresholds. Figure~\ref{fig:events} compares Mars-ENS with an ensemble of climatological increments, whose members are the changes observed in the training years over the same interval of the season. The area under the ROC curve of Mars-ENS is 0.82--0.84 for an increase of 0.1, 0.82--0.85 for 0.2 and 0.74--0.80 for 0.5, against 0.64--0.72, 0.58--0.73 and 0.53--0.66 for the climatological increments. The Brier skill score against the event frequency is 0.16--0.21, 0.14--0.20 and 0.07--0.17 for Mars-ENS, whereas the climatological increments stay within $\pm 0.04$ of zero. Up to 10 sols ahead, the ensemble separates places where the dust will increase from places where it will not, which the seasonal cycle alone cannot do.

\subsection{Response to the 2018 global dust storm: prescribed-dust experiments}
\begin{figure}[!tbp]
\centering
\includegraphics[width=0.9\textwidth]{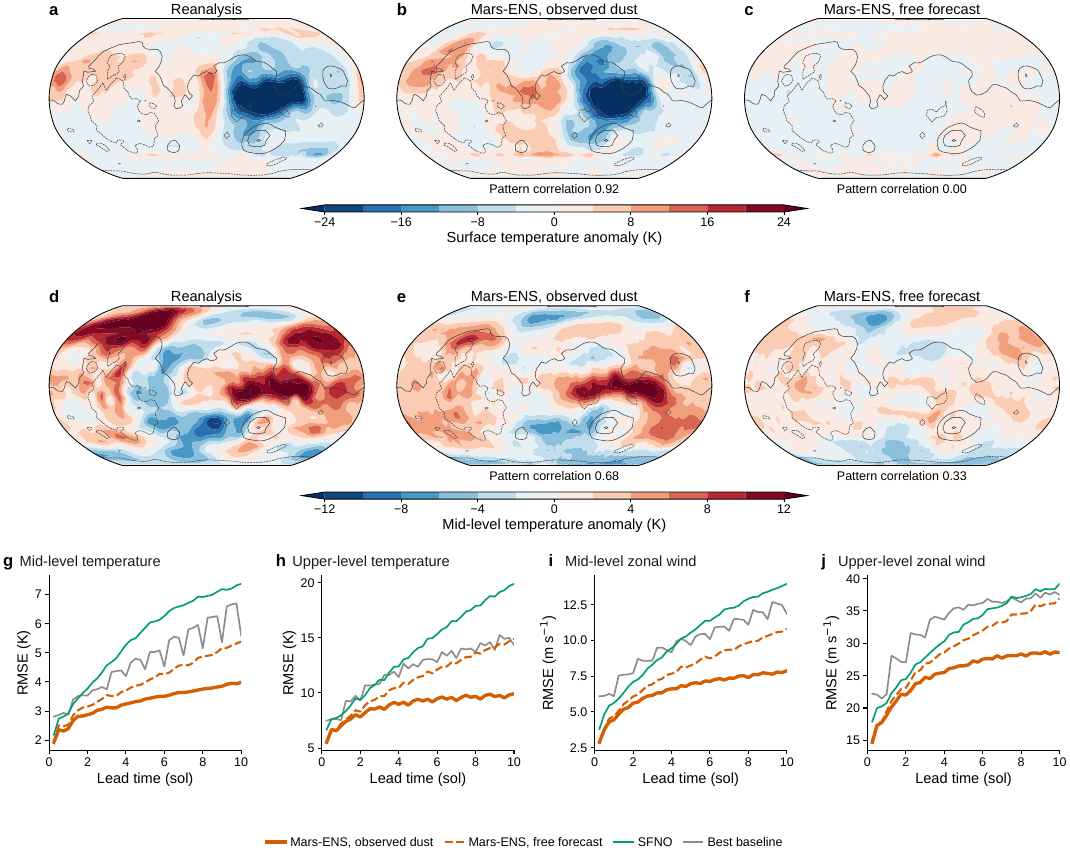}
\caption{\textbf{Response of the atmosphere to the 2018 global dust storm.} \textbf{a}--\textbf{c}, Surface temperature departure from the training-year climatology five sols after a start at \Ls\ = 188$^\circ$ of MY34 in the reanalysis, in the Mars-ENS forecast with the dust column prescribed from the reanalysis, and in the free Mars-ENS forecast. \textbf{d}--\textbf{f}, The same for the temperature at $\sigma = 0.56$. \textbf{g}--\textbf{j}, RMSE over the 23 forecasts started at \Ls\ = 183--200$^\circ$ for the temperature at $\sigma = 0.56$ and $\sigma = 0.009$ and the zonal wind at the same levels.}
\label{fig:response}
\end{figure}

The global dust storm of MY34 raises the optical depth to values that occur nowhere in the training years, and it therefore tests what Mars-ENS has learned about the coupling between dust and the circulation. To isolate this coupling, the dust channel of the forecast is replaced by the reanalysis at every step, while all other variables evolve freely. Figure~\ref{fig:response} shows a forecast started at \Ls\ = 188$^\circ$, during the growth of the storm. Five sols later the reanalysis shows a cooling of the daytime surface under the dust and a warming of the middle atmosphere. With the dust prescribed, Mars-ENS reproduces both: the pattern correlation of the surface temperature anomaly with the reanalysis is 0.92, against 0.00 for the free forecast, and the mid-level warming averaged between 50$^\circ$S and 50$^\circ$N is 4.0 K against 5.4 K in the reanalysis at 5 sols and 7.0 K against 7.6 K at 10 sols.

Over the 23 forecasts started in the growth phase (\Ls\ = 183--200$^\circ$), prescribing the dust reduces the RMSE at 10 sols from 5.38 K to 3.98 K for the mid-level temperature, from 14.9 K to 9.92 K for the upper-level temperature, from 10.8 to 7.87 m s$^{-1}$ for the mid-level zonal wind and from 36.9 to 28.6 m s$^{-1}$ for the upper-level zonal wind (Fig.~\ref{fig:response}g--j). The reductions are between 18\% and 33\% for the temperature and winds of the free atmosphere, and the forecast with prescribed dust is below the best baseline (5.59 K, 14.4 K, 11.9 m s$^{-1}$ and 37.5 m s$^{-1}$ at 10 sols) and the SFNO at every lead time. Outside the storm season, prescribing the dust changes the errors by less than 6\%. The thermal and dynamical response of the atmosphere to dust has thus been learned in a form that carries over to a storm stronger than any in the training years. Whether the growth of the storm itself is forecast is a separate question.

\subsection{Dependence of dust storm forecasts on the training years: leave-one-storm-out experiments}
\begin{figure}[!tbp]
\centering
\includegraphics[width=\textwidth]{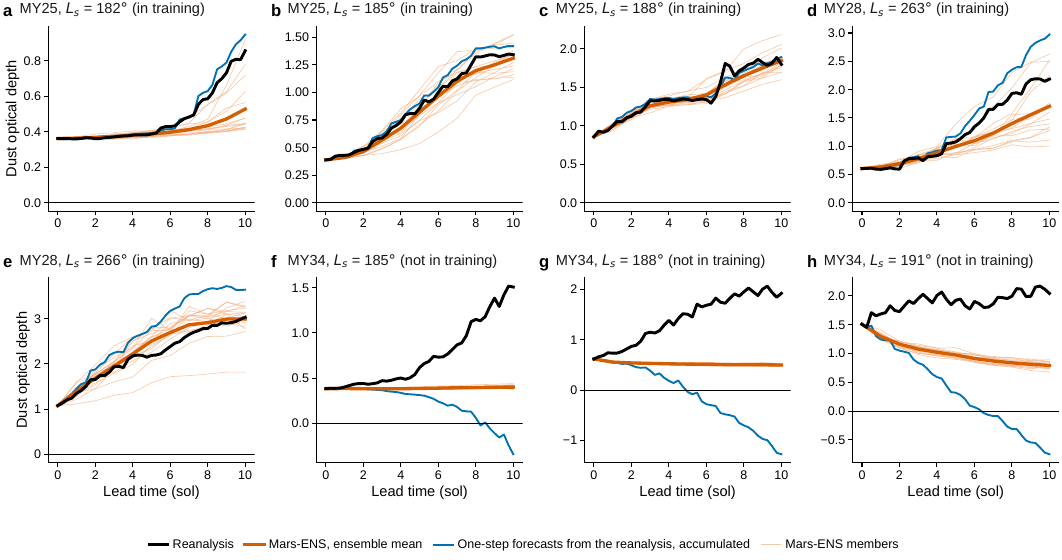}
\caption{\textbf{Global dust storms inside and outside the training years.} Dust optical depth averaged between 60$^\circ$S and 60$^\circ$N for forecasts started during the growth of the storms of MY25 and MY28 (training years; \textbf{a}--\textbf{e}) and MY34 (test year; \textbf{f}--\textbf{h}). The blue line accumulates the one-step forecasts made from the reanalysis itself.}
\label{fig:memo}
\end{figure}

For the two global storms of the training years, free forecasts of Mars-ENS follow the reanalysis closely (Fig.~\ref{fig:memo}a--e). From a start at \Ls\ = 185$^\circ$ of MY25, the optical depth averaged between 60$^\circ$S and 60$^\circ$N rises to 1.31 after 10 sols against 1.34 in the reanalysis, and from \Ls\ = 266$^\circ$ of MY28 to 2.99 against 3.03. For the storm of MY34, which lies in the test years, the forecasts started during the growth keep the optical depth near its initial value while the reanalysis rises from 0.39 to 1.4 within 10 sols (Fig.~\ref{fig:memo}f--h). The same contrast appears when the network is given the reanalysis at every step: its one-step changes add up to the observed growth in MY25 and MY28 and to a decrease in MY34.

\begin{figure}[!tbp]
\centering
\includegraphics[width=\textwidth]{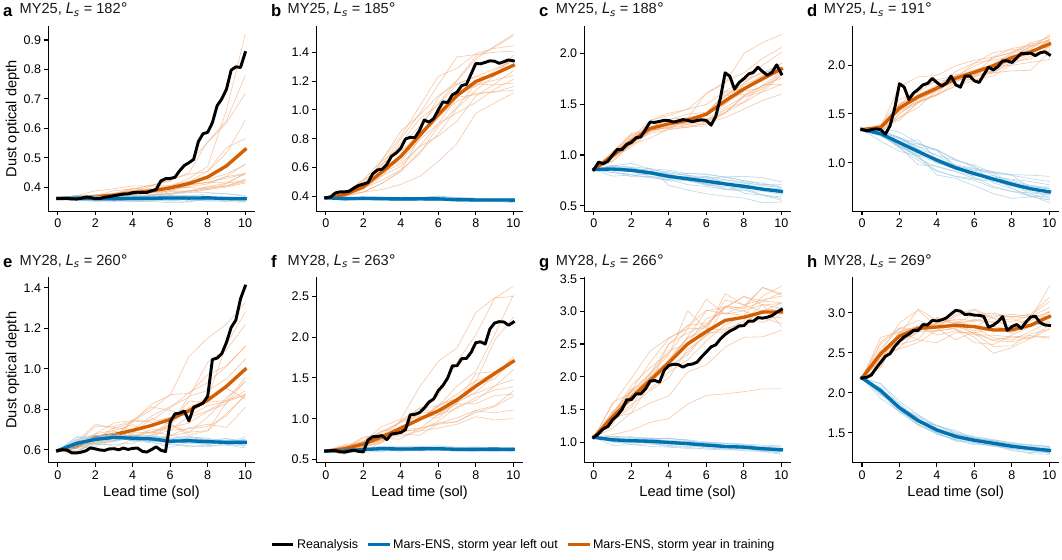}
\caption{\textbf{Leave-one-storm-out experiments.} Dust optical depth averaged between 60$^\circ$S and 60$^\circ$N for forecasts started during the growth of the storms of MY25 (\textbf{a}--\textbf{d}) and MY28 (\textbf{e}--\textbf{h}). Vermilion, Mars-ENS, whose training years include both storms; blue, the same training sequence without the year of the storm shown. Thin lines are ensemble members.}
\label{fig:loso}
\end{figure}

To determine whether this contrast reflects the storms or the training, we repeat the complete training sequence twice, once without MY25 and once without MY28, and forecast the storm that was left out (Fig.~\ref{fig:loso}). In all eight forecasts the growth disappears. For the four starts in MY25, the optical depth after 10 sols is 0.86, 1.34, 1.80 and 2.10 in the reanalysis and 0.53, 1.31, 1.85 and 2.22 for Mars-ENS, but 0.36, 0.37, 0.64 and 0.70 for the model trained without MY25. For MY28 the values are 1.41, 2.18, 3.03 and 2.84 in the reanalysis, 1.00, 1.70, 2.99 and 2.95 for Mars-ENS and 0.64, 0.62, 0.88 and 1.28 without MY28. Each of the two models still follows the storm that remained in its training years, and their errors in the validation year differ from those of Mars-ENS by 0.2--0.8\% on average. The forecast of the growth of a global dust storm, in other words, rests on the storms contained in the training years, whereas the skill outside such storms does not; data-driven forecasts of Martian dust storms have to be evaluated in years withheld from training.

\subsection{Internal features that carry the forecast of storm growth: sparse autoencoder analysis}
To locate the storm forecast inside the network, we train a sparse autoencoder on the activations of Mars-ENS. Sparse autoencoders decompose the activations of a network into a large set of sparsely active features \citep{cunningham2023,gao2024} and have revealed physically interpretable features in terrestrial weather models \citep{macmillan2025,cheon2026kansae}. The autoencoder is trained on the output of the fourth of the six full-width blocks in the training years and represents each of the 648 tokens with 32 of 2,048 features (Methods). For every feature we estimate its contribution to the predicted change of the area-mean optical depth during the growth of the MY25 and MY28 storms, rank the features by this contribution, and repeat the 10-sol forecasts with the highest-ranked features switched off (ablated to zero) at every step.

\begin{figure}[!tbp]
\centering
\includegraphics[width=\textwidth]{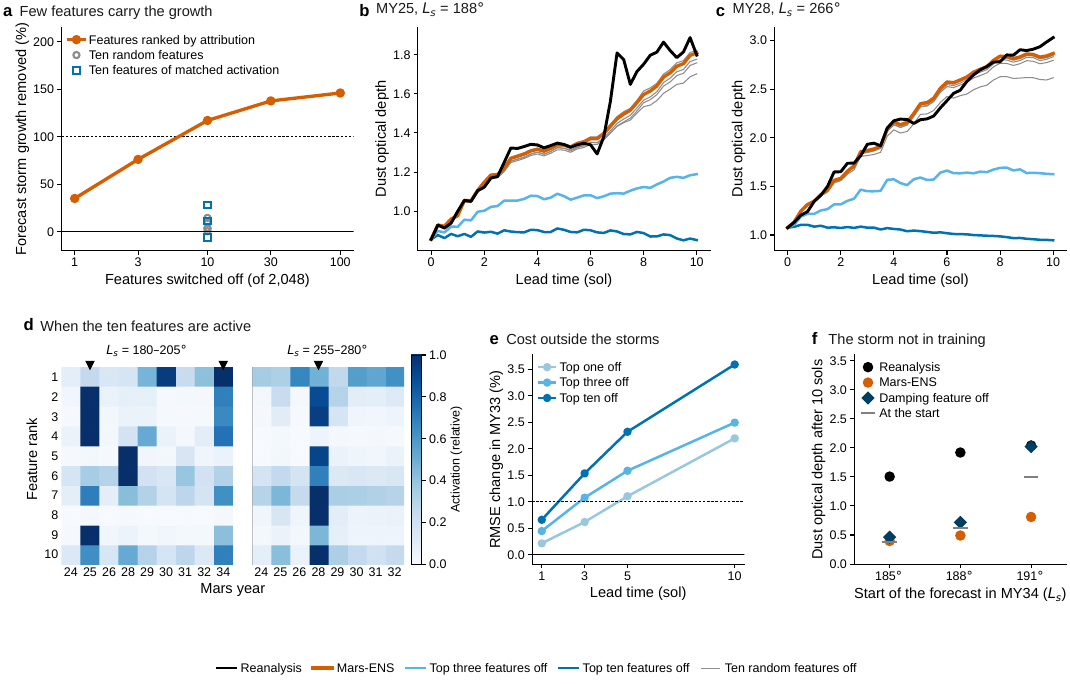}
\caption{\textbf{Internal features that carry the forecast of storm growth.} \textbf{a}, Share of the forecast 10-sol growth of the area-mean dust optical depth (eight starts in the MY25 and MY28 storms) that is removed when the features with the largest contribution are switched off; open symbols show ten random features (five draws) and ten features matched in mean activation (three draws). \textbf{b},\textbf{c}, Forecasts from one start in each training storm with features switched off; thin gray lines, ten random features off. \textbf{d}, Mean activation of the ten features by Mars year in the seasons of the MY25 and MY28 storms, scaled by the maximum of each row; MY34 is a test year, and triangles mark the global dust storms. \textbf{e}, Change of the validation-year RMSE, averaged over all channels, with the first one, three and ten features switched off; the dashed line marks 1\%. \textbf{f}, Optical depth 10 sols after three starts in the 2018 storm in the reanalysis, in Mars-ENS and with the damping feature switched off; gray bars give the value at the start.}
\label{fig:sae}
\end{figure}

The forecast growth rests on a small number of features (Fig.~\ref{fig:sae}a). Switching off the first feature removes 35\% of the growth forecast over 10 sols in the eight starts of the two training storms, the first three remove 76\%, and the first ten remove all of it: the optical depth then stays near its initial value, as in the forecasts of the model trained without the storm (Fig.~\ref{fig:sae}b,c). The ten features account for 9\% of the norm of the activations. Ten features drawn at random remove 0--14\% of the growth, and ten features matched to the selected ones in mean activation between $-6$\% and 28\%. With an autoencoder based on Kolmogorov--Arnold networks \citep{cheon2026kansae}, the first ten features remove 92\% of the growth, against $-1$ to 5\% for random and $-9$ to 8\% for matched features. With the ten features switched off, the RMSE in the validation year rises by 0.7\% at 1 sol and 3.6\% at 10 sols, and that of dust by 7--14\% (Fig.~\ref{fig:sae}e), which indicates that the same features also serve the forecast of dust outside global storms.

The ten features fall into two groups according to when they are active (Fig.~\ref{fig:sae}d). Four features are active under heavy dust: three in all three storms, the 2018 storm of the test year included, and one in the two storms that grew near \Ls\ = 190$^\circ$ (MY25 and MY34); in the other years they are weak at the same season. Switching off these four removes 52\% of the forecast growth in MY25 and 73\% in MY28. Three further features are active in MY28 only, and one of them is active throughout that year, including the season before the storm (mean activation 0.58 at \Ls\ = 180--205$^\circ$ against at most 0.09 in the other training years). Switching off these three removes 53\% of the growth in MY28 and 7\% in MY25. Part of the forecast of the MY28 storm is thus carried by features that identify the year rather than the state of the dust, which is the counterpart inside the network of the leave-one-storm-out result.

In the 2018 storm, the features that drive the growth are active as well, and their estimated contribution per forecast step is similar to that in MY25 ($+0.047$ against $+0.052$ in optical depth for the ten features). The difference lies in a single feature that is active in 94\% of the training states and lowers the dust: its contribution is $-0.036$ per step in the 2018 storm against $-0.002$ in MY25 and $-0.007$ in MY28, which reverses the sign of the predicted change. With this feature switched off, the forecasts started at \Ls\ = 185$^\circ$, 188$^\circ$ and 191$^\circ$ of MY34 reach optical depths of 0.46, 0.72 and 2.02 after 10 sols, compared with 0.40, 0.49 and 0.81 for Mars-ENS and 1.51, 1.92 and 2.04 in the reanalysis (Fig.~\ref{fig:sae}f). Dust that is already airborne at the start is then maintained and grows as in the reanalysis, whereas a forecast started before the onset stays low, and in the training storms the same intervention raises the forecast growth by 30\% (MY25) and 63\% (MY28). The forecast of a global storm in Mars-ENS is therefore a balance between a few growth features and one damping feature, and the damping prevails in the unseen storm, whose optical depth exceeds the range of the training years.

\FloatBarrier
\section{Discussion}
Mars-ENS produces 50-member ensemble forecasts of the Martian atmosphere, including the dust column, up to 10 sols ahead. In two Mars years withheld from development, its ensemble mean had a lower RMSE than persistence and climatology in 95\% of all combinations of variable and lead time and a lower RMSE than an SFNO and a U-Net trained on the same data in 96\% and 99.9\%, and its CRPS was below that of a climatological ensemble in 91\%. At the InSight landing site the forecast error against the lander pressure stayed at the level of the reanalysis through 10 sols. The model has 20 million parameters, is trained in less than eight hours on one GPU and produces a forecast in seconds, which places ensemble forecasting of Mars within reach of a single workstation.

The experiments also show what a data-driven model learns about Martian dust. Predicting the departure from the climatological change is what makes the surface forecast competitive with persistence on a planet with an 80 K diurnal cycle, and rollout training determines the skill beyond a few sols. The response of the free atmosphere to dust has been learned in a form that extends to the 2018 storm, whose optical depth exceeds the range of the training years. The growth of a global storm, in contrast, is reproduced only when the storm is among the training years, and the sparse autoencoder locates this dependence inside the network: ten of 2,048 features carry the forecast growth of the training storms, three of them are active only in MY28, and in the 2018 storm a single damping feature outweighs the growth features. Outside global storms, the ensemble forecasts where the dust will increase with areas under the ROC curve of 0.74--0.85.

These findings bear on how such models should be evaluated and used. With three global dust storms in the reanalysis record, scores that include a storm seen in training measure recall rather than prediction, and separating the years as done here is necessary for an estimate of operational skill. The measured limits of the present model follow from the same record. In the forecasts started during the growth of the 2018 storm, the optical depth stays near its initial value, and under the storm the daytime surface is forecast too warm: with the dust prescribed, the one-step error of the surface temperature grows from 1.6 K at optical depths of 2--3 to 8.5 K above 5, a range that covers 15\% of the area in MY34 and at most 4\% in the training storms. From 1 sol on, the spread of the dust and surface temperature forecasts is 0.34--0.56 and 0.64--0.82 of the error. Extending the training record with further Mars years and verifying the forecasts against orbital temperature and dust retrievals, as in observation-based systems such as MarsNet \citep{mengwall2026}, are the next steps.

Mars-ENS provides ensemble forecasts of the Martian atmosphere that improve on persistence and climatology across nearly all variables and lead times and indicate where dust will increase, at a cost that allows retraining whenever the reanalysis record is extended. With three global dust storms on record, each further storm in the reanalysis will show how much of the remaining limit lies in the data.

\section{Methods}
\subsection{Data}
We use the OpenMARS reanalysis \citep{holmes2020}, which assimilates temperature profiles and column dust optical depths retrieved from the Thermal Emission Spectrometer and the Mars Climate Sounder \citep{mccleese2007} into a Mars GCM. The data cover MY24 to MY35 on a 5$^\circ$ latitude--longitude grid (36 by 72 points) with 35 sigma levels and 12 analyses per sol; the record has a gap between \Ls\ = 86$^\circ$ of MY27 and \Ls\ = 13$^\circ$ of MY28. The state consists of the zonal wind, the meridional wind and the temperature on the 35 levels, the surface pressure, the surface temperature, the CO$_2$ ice cover and the column dust optical depth, giving 109 channels. The dust optical depth is modeled as its logarithm with a floor of 0.01. All channels are standardized with the mean and standard deviation of the training years. The topography and the top-of-atmosphere insolation at $t$, $t + 1/8$ sol and $t + 1/4$ sol, computed from the areocentric solar longitude \Ls\ and the local time, are supplied as forcing.

The years are divided by Mars year: MY24--32 for training (63,544 samples), MY33 for validation and MY34--35 for testing. Every design decision, including those of the ablation study, was made on MY33. The test years were scored once with the final model. Forecasts are started every 1.25 sols, so that the starts cycle through four times of day, which gives 527 forecasts in the validation year and 1,062 in the test years. For the comparison at the InSight landing site, we use the hourly pressure of the lander paired with the reanalysis from the data set of Uprety et al. \citep{uprety2025}; 610 of the test forecasts overlap the lander record.

\subsection{Baselines and comparison models}
Four reference forecasts are computed for every start. Persistence keeps the initial state. Diurnal persistence takes, for each valid time, the most recent analysis at the same time of day at or before the start. The climatology is the mean of the training years in bins of 5$^\circ$ of \Ls\ and 1/12 sol of the time of day, and anomaly persistence adds the departure of the initial state from the climatology to the climatology of the valid time. For the probabilistic scores, a climatological ensemble is formed from the analyses of the nine training years at the same time of day and within 2.5$^\circ$ of \Ls\ of the valid time. In tables and text, the best baseline is the lowest score among these references at each lead time.

Two deterministic networks are trained with the same inputs, forcing, target and schedule as the first stage of Mars-ENS. The SFNO was proposed for stable autoregressive forecasting on the sphere and applies its operators in the space of spherical harmonics \citep{bonev2023}; we use eight layers with an embedding dimension of 256 (21.1 million parameters). The U-Net was initially proposed for image segmentation \citep{ronneberger2015} and is a common backbone of weather emulators; we use three resolution levels with widths of 64, 128 and 256 (3.8 million parameters). The TCN and TiDE models of Uprety et al. \citep{uprety2025} are point models that forecast the time series of one grid box; they are retrained on our training years at the grid box of the InSight lander with the settings of the original study.

\subsection{Mars-ENS architecture}
Mars-ENS follows the architecture of Sonny \citep{cheon2026sonny} and Sonny-ENS \citep{cheon2026sonnyens}, which were developed for medium-range forecasting on Earth. The two input states and the forcing are divided into a dynamics group (winds and surface pressure) and a thermodynamics group (temperature, surface temperature, CO$_2$ ice and dust). Each group passes through a convolutional stem at full resolution, with padding that respects the periodicity in longitude and the change of sign of the wind components across the poles, and is divided into patches of 2 by 2 grid points, giving 18 by 36 tokens. Six transformer blocks of width 192 act on the dynamics tokens. Their output is concatenated with the thermodynamics tokens, and six blocks of width 384 act on the result. Each block applies global self-attention with rotary position encoding in latitude and longitude, a gated feed-forward layer and adaptive layer normalization; spherical-harmonic features up to degree 12 are added to the tokens. The season and the time of day enter through the insolation fields, which are concatenated to the thermodynamics group together with the topography. A transposed convolution returns the tokens to the grid, where they are combined with the stem features and passed through a convolutional head of width 256 that outputs the 109 channels. Dropout with a rate of 0.1 is applied in every block. The network has 20.4 million parameters.

The network predicts the standardized change of the state over a quarter sol. For the surface set, which consists of the surface temperature, the temperature on the 11 lowest levels ($\sigma \geq 0.87$) and the surface pressure, the target is the departure of this change from the climatological change between the same two times of the season and day,
\begin{equation}
y = \left[x(t + \tfrac{1}{4}) - x(t)\right] - \left[\bar{x}(t + \tfrac{1}{4}) - \bar{x}(t)\right],
\end{equation}
where $\bar{x}$ is the training-year climatology. During a rollout, the climatological change is added back and each channel is limited to the range that it spans in the training years at each latitude.

\subsection{Training}
Training proceeds in three stages, with the Muon optimizer for the weight matrices and AdamW for the remaining parameters \citep{liu2025muon}, a cosine learning-rate schedule and an exponential moving average of the weights. In the first stage, the network is trained for 30 epochs on the one-step target with a latitude- and variable-weighted mean-square error (batch size 16, peak learning rate $5 \times 10^{-4}$). In the second stage, it is trained for 5 epochs with the fair CRPS \citep{ferro2014} of two members that share the input and differ in their dropout masks \citep{gal2016}. In the third stage, the fair CRPS is applied to every step of a rollout whose length increases during training: from 0.5 to 2 sols (6,000 iterations), from 2 to 6 sols (4,000 iterations) and from 6 to 10 sols (3,000 iterations). From the second rollout stage on, the loss weights of the surface temperature and the surface pressure are raised by a factor of 10 and that of the dust by a factor of 6. In the last rollout stage, the loss of each step is divided by its running mean, so that the long lead times, where the errors are largest, do not dominate the gradient. The five runs take 3.2, 0.9, 0.6, 1.2 and 1.8 hours on one NVIDIA A40 GPU. At inference, 50 members are generated with independent dropout masks at every step.

\subsection{Evaluation metrics}
All scores are averaged over the grid with weights $w_i$ proportional to the cosine of latitude and normalized to a mean of one. For a variable with forecast $f$ and reanalysis $o$, the RMSE at a lead time is
\begin{equation}
\mathrm{RMSE} = \sqrt{\frac{1}{N}\sum_{n=1}^{N}\frac{1}{G}\sum_{i=1}^{G} w_i \left(f_{n,i} - o_{n,i}\right)^2},
\end{equation}
where $n$ runs over the $N$ forecasts and $i$ over the $G$ grid points; $f$ is the ensemble mean for Mars-ENS. A lower RMSE indicates a more accurate forecast.

The probabilistic skill is measured with the fair CRPS \citep{hersbach2000,ferro2014} of the $M$ members $x_m$,
\begin{equation}
\mathrm{CRPS} = \frac{1}{M}\sum_{m=1}^{M}\left|x_m - o\right| - \frac{1}{2M(M-1)}\sum_{m=1}^{M}\sum_{k=1}^{M}\left|x_m - x_k\right|,
\end{equation}
averaged in the same way as the squared error. The CRPS has the unit of the variable, rewards both accuracy and an appropriate spread, and reduces to the mean absolute error for a single forecast. The skill against a reference is $1 - \mathrm{CRPS}/\mathrm{CRPS}_{\mathrm{ref}}$.

The reliability of the ensemble spread is measured by the ratio of spread to error \citep{fortin2014},
\begin{equation}
\mathrm{SSR} = \sqrt{\frac{M+1}{M}\,\frac{\overline{s^2}}{\overline{\left(\bar{x} - o\right)^2}}},
\end{equation}
where $s^2$ is the variance of the members, $\bar{x}$ their mean and the overbars denote the weighted average over forecasts and grid points. A value of one indicates that the spread matches the error of the ensemble mean.

For the dust growth events, the forecast probability $p$ is the fraction of members in which the optical depth increases by at least the threshold, and $e \in \{0, 1\}$ marks the occurrence in the reanalysis. The Brier score \citep{brier1950} is $\mathrm{BS} = \overline{(p - e)^2}$, and the Brier skill score against the event frequency $\bar{e}$ is $\mathrm{BSS} = 1 - \mathrm{BS}/[\bar{e}(1 - \bar{e})]$; positive values indicate skill beyond the knowledge of how often the event occurs. The area under the ROC curve \citep{mason1982} measures discrimination and is 0.5 for a forecast without it and 1 for a perfect one.

The agreement of two maps $a$ and $b$ is measured with the centered pattern correlation,
\begin{equation}
r = \frac{\sum_i w_i\,(a_i - \langle a\rangle)(b_i - \langle b\rangle)}{\sqrt{\sum_i w_i\,(a_i - \langle a\rangle)^2\,\sum_i w_i\,(b_i - \langle b\rangle)^2}},
\end{equation}
where $\langle\cdot\rangle$ is the weighted mean over the globe.

\subsection{Prescribed-dust and leave-one-storm-out experiments}
In the prescribed-dust experiments, the dust channel of every member is overwritten with the reanalysis after each step of the rollout, and all other channels evolve freely. The 50-member forecasts are repeated in this way for all 1,062 starts of the test years. The growth phase of the 2018 storm is defined as the 23 starts between \Ls\ = 183$^\circ$ and 200$^\circ$ of MY34, and the storm season as \Ls\ = 180--300$^\circ$ of MY34 (152 starts).

In the leave-one-storm-out experiments, all three training stages are repeated from random initialization with MY25 or MY28 removed from the training samples; the settings are those of Mars-ENS. Forecasts of 16 members are started at four times during the growth of each storm (\Ls\ = 182$^\circ$, 185$^\circ$, 188$^\circ$ and 191$^\circ$ of MY25 and \Ls\ = 260$^\circ$, 263$^\circ$, 266$^\circ$ and 269$^\circ$ of MY28). The accumulated one-step forecasts in Fig.~\ref{fig:memo} are obtained by forecasting one step from the reanalysis at every time and summing the predicted changes of the area-mean optical depth.

\subsection{Sparse autoencoder analysis}
The activations are taken at the output of the fourth block of the second stage (width 384, 648 tokens) with dropout disabled, for 7,943 states of the training years (every eighth analysis), which gives 5.1 million tokens; 5\% of the states are held out. Because five of the 384 dimensions carry 48\% of the variance, each dimension is standardized with its mean and standard deviation $s$. The autoencoder \citep{gao2024} encodes a standardized activation $z$ as
\begin{equation}
f = \mathrm{TopK}\left(\mathrm{ReLU}\left(W_e (z - b) + b_e\right)\right),
\end{equation}
which keeps the $K = 32$ largest of 2,048 features, and decodes it as $\hat{z} = W_d f + b$, where the columns $d_j$ of $W_d$ have unit norm. An auxiliary loss on features that have not been active for two million tokens keeps all features in use. The autoencoder is trained for 12 epochs with Adam and explains 82\% of the variance of the held-out activations. In the variant based on Kolmogorov--Arnold networks \citep{cheon2026kansae}, each feature passes through a learned spline gain before the decoder (81\%).

The contribution of feature $j$ to the predicted change of the area-mean optical depth $\bar{\tau}$ over one step is estimated to first order as
\begin{equation}
A_j = \sum_{t} f_{j,t}\,\left(s \odot \frac{\partial \bar{\tau}}{\partial h_t}\right)\cdot d_j ,
\end{equation}
where $h_t$ is the activation of token $t$ and the gradient is evaluated with reanalysis inputs at every quarter sol of the growth windows (100 states in MY25, 95 in MY28 and, for description only, 80 in MY34). The features are ranked by the mean of $A_j$ over the two training storms after division by the summed predicted growth of each storm. To switch off a set of features $J$, the output of the block is replaced by $h_t - s \odot \sum_{j \in J} f_{j,t}\, d_j$ at every step and in every member, which leaves the part of the activation that the autoencoder does not reconstruct unchanged. The forecasts use 16 members and the same dropout masks with and without the intervention. The random control draws ten features among those active in the growth windows, and the matched control takes for each selected feature the feature closest to it in mean activation. The change outside storms is measured on 64 starts of the validation year. The criterion fixed before the analysis was that switching off at most ten features removes at least half of the forecast growth of the training storms while changing the validation-year RMSE by at most 1\%; the first condition was met, and the RMSE change exceeded 1\% from a lead time of 3 sols. The features were selected with the two training storms only, and the activations and interventions in MY34 were examined afterwards.

\section*{Data availability}
The OpenMARS reanalysis is available from the Open Research Data Online repository of the Open University, and the analysis-ready version used here from \url{https://huggingface.co/datasets/ananyo01/ARCO-OpenMars}. The InSight observations paired with the reanalysis are available from \url{https://github.com/amelBennaceur/OpenMarsML}.

\section*{Code availability}
The code of Mars-ENS, the trained weights and the scripts that produce the figures will be made available in a public repository upon publication.

\section*{Author contributions}
M.C. conceived the study, developed the model, performed the experiments and wrote the manuscript.

\section*{Competing interests}
The author declares no competing interests.

\end{document}